\documentclass{article}

\usepackage{iclr2027_conference,times}

\usepackage{amsmath,amsfonts,bm}

\def\eqref#1{equation~\ref{#1}}

\def\1{\bm{1}}

\def\mU{{\bm{U}}}
\def\mV{{\bm{V}}}
\def\mW{{\bm{W}}}

\def\mSigma{{\bm{\Sigma}}}

\DeclareMathAlphabet{\mathsfit}{\encodingdefault}{\sfdefault}{m}{sl}
\SetMathAlphabet{\mathsfit}{bold}{\encodingdefault}{\sfdefault}{bx}{n}

\usepackage{booktabs}
\usepackage{tabularx}
\newcolumntype{Y}{>{\centering\arraybackslash}X}
\usepackage{multirow}
\usepackage{caption}
\usepackage[table]{xcolor}

\usepackage{algorithm}
\usepackage{algpseudocode}

\usepackage{wrapfig}
\usepackage{wrapstuff}
\usepackage{needspace}

\usepackage{url}
\usepackage{hyperref}

\usepackage{graphicx}

\usepackage{pifont}

\usepackage{placeins}
\usepackage{amssymb}
\usepackage{enumitem}

\definecolor{Gray}{gray}{0.9}
\definecolor{Red}{rgb}{0.768, 0.054, 0.054}
\definecolor{Blue}{rgb}{0.152, 0.294, 0.925}
\definecolor{URL}{rgb}{0,0.4,0.7}
\definecolor{Green}{rgb}{0,0.9,0}
\DeclareRobustCommand{\revcolor}{}

\hypersetup{
    colorlinks=true,
    citecolor=teal,
    linkcolor=Red,
    urlcolor=URL,
}

\definecolor{gain}{HTML}{EEEEEE}
\definecolor{ourrow}{HTML}{DCE6F1}

\newcommand{\bmgamma}{\bm{\gamma}}
\newcommand{\bmsigma}{\bm{\sigma}}

\title{Spectral Components Require \\Distinct Coefficients in Model Merging}

\author{Sunho Lee, Pureum Kim, Hae Beom Lee$^{\dagger}$, Kyong Hwan Jin$^{\dagger}$\\
Department of Electrical Engineering\\
Korea University\\
\texttt{\{suno2480, pureum\_kim, haebeomlee, kyong\_jin\}@korea.ac.kr} \\
}

\iclrfinalcopy

\begin{document}

\maketitle
{\renewcommand{\thefootnote}{\fnsymbol{footnote}}\footnotetext[2]{Co-corresponding authors.}}
\lhead{Preprint}
\vspace{-24pt}

\begin{abstract}

Model merging combines task-specific experts into a single multi-task model without joint retraining.
Cross-task orthogonalization eliminates overlap between the retained task subspaces in weight space, yet the merged model's predictions still differ from those of the task experts.
We show that reweighting retained spectral components reduces this expert discrepancy while keeping their directions fixed.
We find that spectral components from the same task and layer affect expert discrepancy differently and therefore require distinct coefficients.
{\revcolor 
Accordingly, we jointly learn component-wise spectral coefficients in this fixed orthogonal basis by matching expert predictions on a small set of calibration inputs, without labels or test-time data.
}
Across three CLIP backbones and benchmarks of 8, 14, and 20 tasks, our method achieves the highest accuracy among the evaluated methods in all nine settings.
On ViT-B/32, it improves normalized accuracy over the strongest baseline by 3.2, 4.0, and 6.3 percentage points with 8, 14, and 20 tasks, respectively.
Experiments on MergeBench further show improvements over the evaluated merging baselines for both base and instruction-tuned Llama-3.2-3B models.

\end{abstract}

\vspace{-16pt}
\section{Introduction}

Fine-tuning a shared pre-trained model on each downstream task produces task-specific experts, but increases storage and serving cost.
Model merging combines these experts into a single model without joint retraining.
Task Arithmetic~\citep{base:2023ta} represents each expert as a task vector, defined as the weight difference between the expert and the pre-trained model, and sums these vectors in parameter space.
However, adding task vectors from different tasks causes inter-task interference, which remains a central challenge in model merging.

\begin{figure}[t]
\centering
\vspace{-0.1in}
\includegraphics[width=0.99\textwidth]{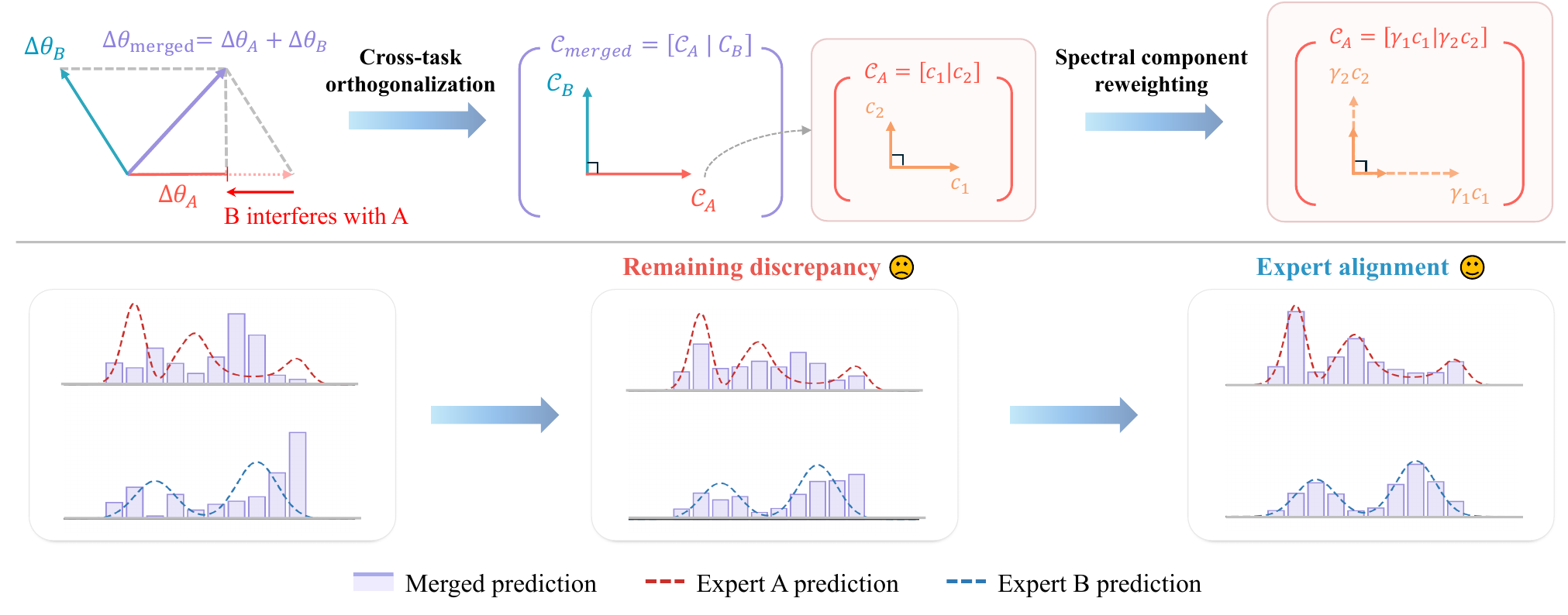}
    \vspace{-4pt}
    \caption{\small
        {\revcolor 
        The top row shows the three stages in weight space from left to right. The task vectors $\Delta\theta_A$ and $\Delta\theta_B$ are not orthogonal, so the component of $\Delta\theta_B$ along $\Delta\theta_A$ (arrow) alters the update for task A when the two are added.
        }
        Cross-task orthogonalization eliminates task-subspace overlap but leaves expert discrepancy. Spectral component reweighting reduces the remaining discrepancy. Here, $\Delta\theta_t$ denotes the task vector for $t$, $\mathcal{C}_t$ its collection of retained spectral components after orthogonalization, $c_j$ an individual component, and $\gamma_j$ its learned scaling coefficient.
    }\label{fig:teaser}
    \vspace{-4pt}
\end{figure}

Spectral merging methods modify the directions or magnitudes of spectral components in task-specific or merged weight updates to mitigate interference~\citep{base:2025tsv, base:2025iso, base:2026esm, base:2026svc}.
TSV-M ~\citep{base:2025tsv} orthogonalizes the retained task subspaces across tasks.
However, we observe that the merged model's predictions still differ from those of the corresponding task experts, a mismatch we refer to as expert discrepancy.
As illustrated in Figure~\ref{fig:teaser}, reweighting the retained spectral components further reduces this discrepancy while keeping their directions fixed.

Existing adaptive merging methods learn coefficients at coarser granularities~\citep{related:2024adamerging, base:2026expert}, while AdaRank~\citep{related:2026adarank} adapts spectral components through binary selection {\revcolor and SWIM-Merging~\citep{related:2026swim} reweights each singular value of the merged update.}
{\revcolor 
Except for Expert Merging, which aligns the merged model with the task experts, these methods minimize the entropy of the merged model's own predictions on test inputs.
}
Our analysis reveals that a small increase in a component's coefficient can reduce expert discrepancy on its source task while increasing the aggregate discrepancy over the other tasks, or vice versa.
These effects vary among components from the same task and layer, {\revcolor so a shared coefficient cannot adjust them separately.}
{\revcolor However, per-component coefficients alone are not enough, since those learned by entropy minimization on calibration inputs fall below the merge they start from.}
We therefore keep the task-structured orthogonal basis fixed and learn a separate coefficient for each retained component.
All coefficients are optimized jointly to match the predictive distributions of the task experts on a small set of unlabeled calibration inputs.

Across three CLIP backbones~\citep{model:clip} and benchmarks of 8, 14, and 20 tasks, our method achieves the highest accuracy among the evaluated methods in all nine settings.
On ViT-B/32, it exceeds the best-performing baseline in each setting by 3.2, 4.0, and 6.3 percentage points in normalized accuracy with 8, 14, and 20 tasks, respectively.
On MergeBench~\citep{llm:mergebench}, it also achieves the highest mean domain score among the evaluated merging methods for both Llama-3.2-3B and Llama-3.2-3B-Instruct.
Our ablations support learning component-wise coefficients jointly across tasks and layers with an expert-aligned objective.

Our contributions are threefold.
\begin{itemize}[itemsep=1mm,parsep=1pt,topsep=0pt,leftmargin=1.5em]
\item We identify expert discrepancy that remains after cross-task orthogonalization and show that components originating from the same task and layer have heterogeneous effects on this discrepancy.
\item We propose spectral component-wise reweighting in a fixed, task-structured orthogonal basis, jointly learning coefficients from expert predictions on unlabeled calibration inputs.
\item We demonstrate the effectiveness of our method across three CLIP backbones with 8, 14, and 20 vision tasks, as well as two language-model settings, achieving the highest average performance among the evaluated merging methods in each setting.
\end{itemize}
\vspace{-3pt}
\section{Related Work}

\paragraph{Model Merging.}
Model merging combines multiple fine-tuned models into a single model.
Early approaches include weight averaging and Fisher-weighted merging~\citep{related:2022modelsoups, related:2022fisher}.
Task Arithmetic~\citep{base:2023ta} introduced task vectors, defined as the parameter differences between fine-tuned and pre-trained models, and showed that adding these vectors can combine capabilities from multiple tasks.
Subsequent work reduces interference among task updates through sparsification and parameter-wise reconciliation~\citep{base:2023ties, related:2024dare, related:2024pcb}.

\vspace{-0.05in}
\paragraph{Spectral Model Merging.}
A complementary line of work exploits the matrix and spectral structure of task updates rather than treating model parameters as flat vectors.
TSV-M~\citep{base:2025tsv} retains dominant singular components of layer-wise task matrices and orthogonalizes cross-task singular directions to reduce interference.
Iso-CTS~\citep{base:2025iso} combines common and task-specific subspaces with an isotropic singular-value spectrum of the merged matrix.
ESM~\citep{base:2026esm} instead constructs essential subspaces from the principal directions of feature shifts induced by task updates and applies polarized scaling.
SVC~\citep{base:2026svc} identifies spectral over-accumulation of shared directions and rescales the singular values of an already merged update in a training- and data-free manner.
All of these methods set the magnitude of each component by a fixed rule derived from the task updates or from the feature shifts they induce, rather than from agreement with the expert predictions.

\vspace{-0.05in}
\paragraph{Adaptive Model Merging.}
Another line of work learns merging coefficients from unlabeled data, {\revcolor 
and these methods differ in the data they optimize on, the signal they optimize, and the unit they reweight.}
AdaMerging~\citep{related:2024adamerging}, AdaRank~\citep{related:2026adarank}, and SWIM-Merging~\citep{related:2026swim} follow a test-time adaptation paradigm, {\revcolor optimizing on unlabeled test inputs} with objectives derived from the merged model's own predictions, typically entropy minimization{\revcolor, without using the experts' predictions}.
They differ mainly in the adapted unit: AdaMerging learns task-wise or layer-wise coefficients, AdaRank learns binary masks {\revcolor over the singular components of each task vector together with} layer-wise coefficients, and SWIM-Merging {\revcolor learns one coefficient per singular value of the already merged update, whose components mix several tasks and carry no task identity}.
Expert Merging~\citep{base:2026expert} instead learns layer-wise or chunk-wise coefficients from unlabeled calibration data by aligning the merged model's hidden states and logits with those of the corresponding experts.

{\revcolor
Our method applies the expert-alignment signal with at the component level.
Every component is attributed to one task through the orthogonalized per-task SVD, and each receives its own continuous coefficient learned from expert predictions on calibration inputs.
}
\vspace{-0.02in}
\section{Preliminaries and Approach}\label{sec:prelim_approach}

\subsection{Task-Structured Orthogonal Basis}

We consider $T$ task-specific models fine-tuned from a shared pre-trained model and merge them layer by layer.
For an arbitrary weight matrix of size $d_{\mathrm{out}}\times d_{\mathrm{in}}$, we omit the layer index for clarity.
\citet{base:2023ta} define a task vector as the difference between fine-tuned and pre-trained model parameters.
For a weight matrix in a given layer, \citet{base:2025tsv} define the corresponding task matrix as $\Delta\mW_t=\mW_t-\mW_0$, where $\mW_t$ and $\mW_0$ denote the fine-tuned and pre-trained weight matrices, respectively.
They apply SVD to each task matrix $\Delta\mW_t$ and retain its top-$k$ singular components, where
$k=\lfloor r/T\rfloor$ and $r=\min(d_{\mathrm{out}},d_{\mathrm{in}})$.
We denote the resulting factors by $\hat\mU_t$, $\hat\mSigma_t$, and $\hat\mV_t$.

The truncated singular-vector matrices are concatenated across tasks as $\hat\mU=[\hat\mU_1,\ldots,\hat\mU_T]$ and $\hat\mV=[\hat\mV_1,\ldots,\hat\mV_T]$.
The singular-value matrices $\hat\mSigma_1,\ldots,\hat\mSigma_T$ form the diagonal blocks of $\hat{\mSigma}$.
Because the retained subspaces from different tasks are generally non-orthogonal, TSV-M~\citep{base:2025tsv} performs cross-task orthogonalization by taking the polar factor of $\hat\mU$, denoted by $\mU^{\perp}$.
Applying the same procedure to $\hat\mV$ yields $\mV^{\perp}$.
The merged task matrix is $\Delta \mW_{\mathrm{merge}}=\mU^{\perp}\hat\mSigma(\mV^{\perp})^{\top}$.
The merged weight at each layer is $\mW_0+\alpha\Delta\mW_{\mathrm{merge}}$, where $\alpha$ is a global scaling coefficient.
Our method fixes $\alpha=1$ and learns component-wise coefficients instead.

\subsection{Expert-Aligned Component-wise Reweighting}

\begin{figure}[t]
\centering
\includegraphics[width=\textwidth]{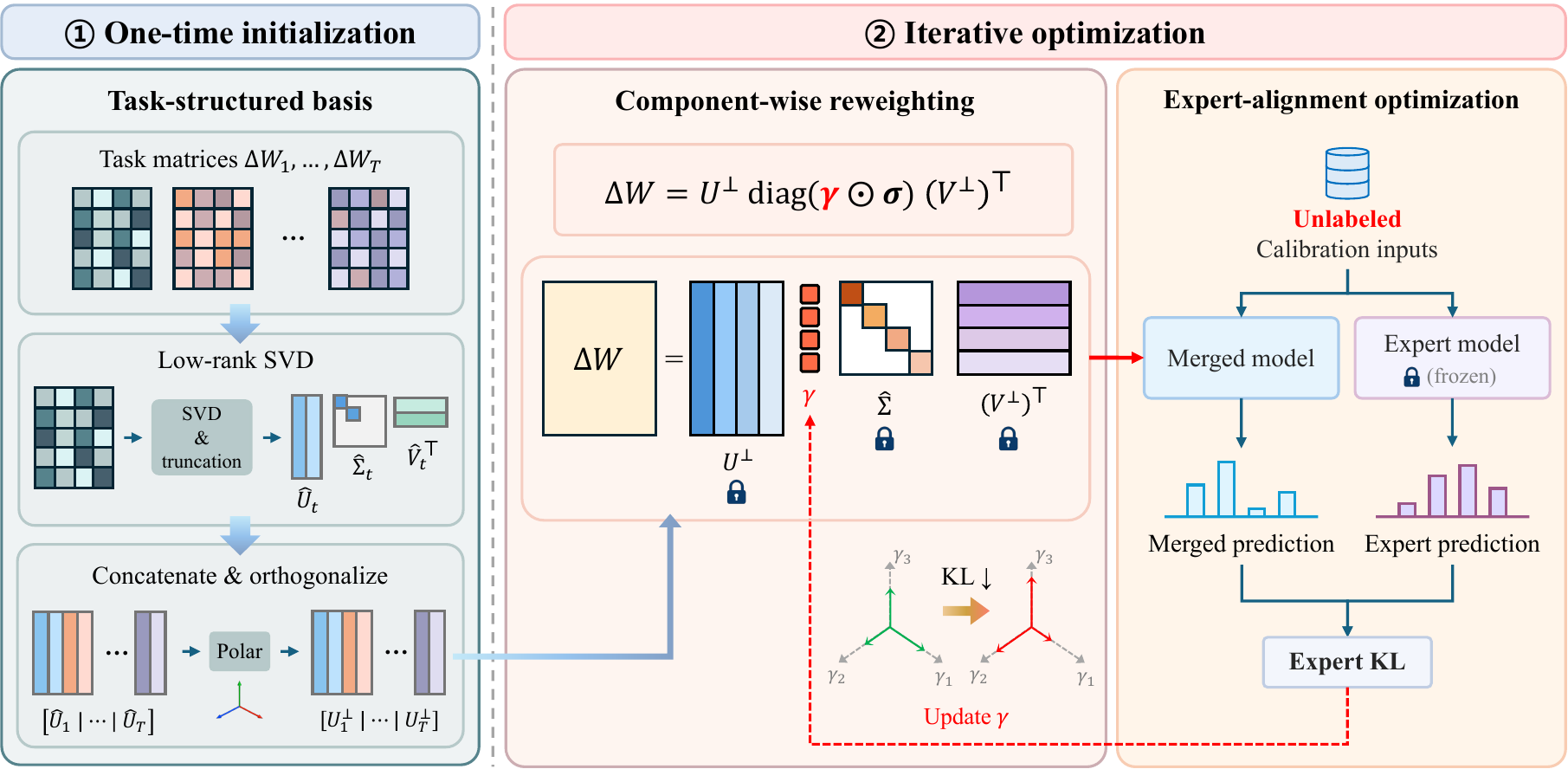}
    \caption{\small
         Overview of our method. Spectral components form a fixed, task-structured orthogonal basis; non-negative coefficients are learned by matching expert predictions on unlabeled calibration inputs.
    }\label{fig:overview}
\end{figure}

Figure~\ref{fig:overview} summarizes our method: we fix a task-structured orthogonal basis and jointly learn non-negative coefficients for its spectral components by matching expert predictions on unlabeled calibration inputs.

\paragraph{Component-wise Coefficient Learning.}
We assign an independent coefficient $\gamma_j$ to each orthogonal component.
Let $m=Tk$ denote the total number of retained components for a weight matrix.
Omitting the layer index, the reweighted update for a single weight matrix is
\begin{equation}\label{eq:froc_update}
    \Delta\mW(\bmgamma)
    =   \mU^\perp
        \operatorname{diag}(\bmgamma\odot\bmsigma)
        (\mV^\perp)^\top
    =   \sum_{j=1}^{m}\gamma_j\sigma_j \mathbf{u}_j^\perp(\mathbf{v}_j^\perp)^\top
    ,
\end{equation}
where $\boldsymbol{\sigma} = \operatorname{diag}(\hat{\boldsymbol{\Sigma}})$ collects the retained singular values.

The merged weight matrix is
\begin{equation}
    \mW_{\text{merged}}
    =   \mW_0 + \Delta\mW(\bmgamma)
    .
\end{equation}
Only the coefficients are learned; the orthogonal basis directions and retained singular values remain fixed.

\paragraph{Expert-aligned Optimization.}
{\revcolor 
Following Expert Merging~\citep{base:2026expert}, we assume access to a small set of unlabeled inputs from each task's distribution, $\mathcal{D}_t^{\mathrm{cal}}$, and to the task experts for computing their predictions on these inputs.
No labels and no test inputs are used.
}
We jointly optimize the coefficients across all merged weight matrices, collectively denoted by $\bmgamma$.
For each task $t$, we split $\mathcal{D}_t^{\mathrm{cal}}$ into disjoint optimization and holdout subsets, $\mathcal{D}_t^{\mathrm{opt}}$ and $\mathcal{D}_t^{\mathrm{hold}}$.
We optimize the coefficients on $\mathcal{D}_t^{\mathrm{opt}}$ and use task-averaged Expert KL on $\mathcal{D}_t^{\mathrm{hold}}$ for early stopping.
The objective is the task-averaged forward KL divergence~\citep{model:KD}:
\begin{equation}\label{eq:expert_kl}
    \mathcal{L}(\boldsymbol{\gamma})
    = \frac{1}{T}\sum_{t=1}^{T}
    \mathbb{E}_{x\sim\mathcal{D}_t^{\mathrm{opt}}}
    \left[
        D_{\mathrm{KL}}
        \left(
            p_t^{\mathrm{expert}}(x)
            \parallel
            p_t^{\mathrm{merged}}(x;\boldsymbol{\gamma})
        \right)
    \right]
    .
\end{equation}
Both predictive distributions are computed using temperature-scaled softmax with temperature $\tau$.
Frozen expert predictions provide targets for jointly optimizing the coefficients under a non-negativity constraint:
\begin{equation}\label{eq:optimization}
    \boldsymbol{\gamma}^{\star}
    = 
    \arg\min_{\boldsymbol{\gamma}\geq\mathbf{0}}
    \mathcal{L}(\boldsymbol{\gamma})
    .
\end{equation}
Allowing signed real-valued coefficients yields similar performance, so we retain the non-negativity constraint to prevent sign reversal of task-derived components (Appendix~\ref{app:coeff}).

\section{Why Component-wise Coefficients?}\label{sec:why_comp}

We investigate why reweighting is needed after cross-task orthogonalization, why its granularity matters, and whether component-wise adjustment reduces cross-task interference.

\subsection{Residual Expert Discrepancy after Orthogonalization}

Cross-task orthogonalization eliminates the pairwise overlap between the retained task subspaces, but leaves expert discrepancy that can be reduced by reweighting the fixed components.
We quantify the overlap between the retained left singular subspaces of distinct tasks $t$ and $t'$ using $\lVert \hat\mU_t^\top \hat\mU_{t'} \rVert_F^2/k$, following~\citet{model:lora}.
This quantity equals the mean squared cosine of the principal angles between the column spaces of $\hat\mU_t$ and $\hat\mU_{t'}$.
We average it over task pairs and layers.
Because $\mU^\perp$ has orthonormal columns, its task-specific column blocks have zero pairwise overlap.

We next examine whether eliminating this overlap also aligns the merged model with the task experts.
For each task $t$, let $p_t^{\mathrm{expert}}$ and $p_t^{\mathrm{merged}}$ denote the predictive distributions of the expert and the merged model.

\begin{wraptable}[8]{r}{0.55\linewidth}
    \centering
    \caption{\small
        Expert discrepancy before and after cross-task orthogonalization and after subsequent reweighting on ViT-B/32 with 8 tasks.
    }\label{tab:discrepancy}
    \vspace{-5pt}
    \resizebox{\linewidth}{!}{
        \begin{tabular}{l cc cc}
            \toprule[1.2pt]
            & \multicolumn{2}{c}{Orthogonalization}
            & \multicolumn{2}{c}{+ Reweighting} \\
            \cmidrule(lr){2-3}\cmidrule(lr){4-5}
                                    & Before    & After     & Layer $\times$ Task   & Component \\
            \midrule
            Task-subspace overlap   & Non-zero  & 0.0       & 0.0                   & 0.0 \\
            Expert KL               & 0.96      & 0.43      & 0.30                  & 0.19 \\
            Top-1 disagreement (\%) & 30.33     & 14.80     & 10.79                 & 7.78 \\
            \bottomrule[1.2pt]
        \end{tabular}
    }
\end{wraptable}

We measure expert discrepancy using Expert KL, defined as $D_\mathrm{KL}(p_t^{\mathrm{expert}} \parallel p_t^{\mathrm{merged}})$ averaged over test inputs, and top-1 disagreement, defined as the percentage of test inputs for which the two models predict different classes.
Both metrics are averaged over tasks.

\begin{figure}[t]
\centering
\vspace{-0.1in}
\includegraphics[width=0.85\textwidth]{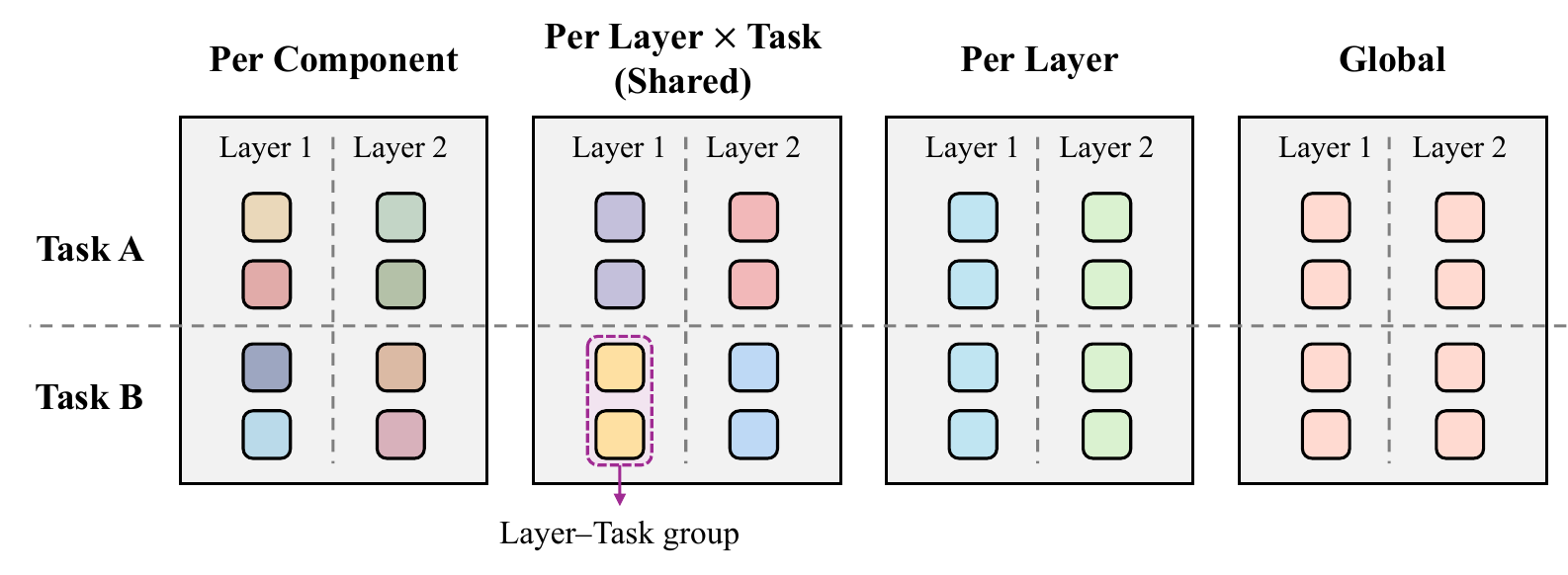}
    \vspace{-0.15in}
    \caption{\small
        Coefficient sharing at four granularities. Components with the same color share one coefficient.
    }\label{fig:layer}
\vspace{-0.1in}
\end{figure}

Table~\ref{tab:discrepancy} shows that orthogonalization eliminates task-subspace overlap, yet leaves substantial expert discrepancy.
With the orthogonal basis fixed, learning one shared coefficient per layer--task group\footnote{Figure~\ref{fig:layer} illustrates coefficient sharing at different granularities.
We refer to components originating from the same task and layer as a layer--task group.} on a separate calibration set reduces test-set Expert KL from 0.43 to 0.30 and top-1 disagreement from 14.80\% to 10.79\%.
Learning a separate coefficient for each component further reduces Expert KL and top-1 disagreement to 0.19 and 7.78\%, respectively.
Both parameterizations preserve zero task-subspace overlap.

These results show that \textbf{1)} cross-task orthogonalization alone leaves substantial expert discrepancy, \textbf{2)} Expert KL correlates with top-1 disagreement, and \textbf{3)} reweighting granularity matters.
To investigate why finer-grained reweighting is more effective, we next examine how individual components within the same layer--task group affect expert discrepancy across tasks.

\subsection{Heterogeneous Component Effects}\label{sec:heterogeneous}

\begin{wrapfigure}[19]{r}{0.45\linewidth}
\vspace{-6pt}
\centering
\includegraphics[width=0.9\linewidth]{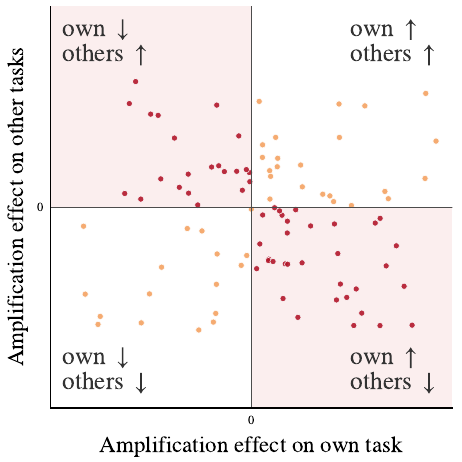}
    \vspace{-2pt}
    \caption{\small
        Source-task and aggregated other-task Expert KL effects for 96 components in one Cars layer--task group.
    }\label{fig:sensitivity}
\end{wrapfigure}

We observe that components within the same layer--task group can have different cross-task effects, motivating adjustments beyond a shared group scale.
A shared coefficient scales all components in a group equally and therefore preserves their relative magnitudes.
To examine whether individual components favor different adjustments, we measure how increasing each component's coefficient changes Expert KL across tasks\footnote{Appendix~\ref{app:provenance} shows that components retain substantial geometric correspondence with their index-assigned source tasks after polar orthogonalization, supporting the source-task interpretation in our analysis.}.

Let $\gamma_j$ scale the $j$-th spectral component, with $\bmgamma=\mathbf{1}$ representing the orthogonalized merge before reweighting.
At this point, we compute the derivatives of Expert KL with respect to $\gamma_j$, holding all other coefficients fixed.
We plot the negative derivatives so that positive values indicate that a small increase in $\gamma_j$ reduces Expert KL.
For the other tasks, we sum their derivatives; both source-task and other-task contributions are divided by $T$ to match the task-averaged objective.

Figure~\ref{fig:sensitivity} shows heterogeneous effects among components within a single layer--task group.
Of the 96 components, $58\%$ fall in the red regions, where the source-task and aggregate other-task derivatives have opposite signs.
For these components, a small coefficient increase reduces source-task Expert KL but increases aggregate other-task Expert KL, or vice versa (all tasks in Appendix~\ref{app:heterogeneous}).
Thus, components from the same source task and layer need not affect expert discrepancy in the same way.
A shared coefficient couples these distinct effects through a uniform change in scale.
Within a group, amplifying some components reduces Expert KL on both the source and other tasks while amplifying others increases it on both, yet a shared coefficient must scale them in the same direction.

These observations suggest that a single shared scale may be too restrictive and that the relative weighting of components within a group may matter.
{\revcolor 
Because these derivatives are local effects at $\bmgamma=\mathbf{1}$, they motivate distinct coefficients but do not by themselves establish that distinct coefficients are necessary.
In Section~\ref{sec:subspace}, we therefore test the within-group allocation directly.
}

\vspace{-0.04in}
\subsection{Component Redistribution Reduces Cross-Task Interference}\label{sec:subspace}

\begin{table}[t]
\centering
\caption{\small
    Cross-task interference under two coefficient parameterizations on ViT-B/32 with 8 tasks. Source-Task Only keeps only the evaluated task's components; All-Task Merge keeps all. Values are task-averaged recovered fractions, computed per task as $(\mathrm{acc}-\mathrm{acc}_{\mathrm{zs}})/(\mathrm{acc}_{\mathrm{ft}}-\mathrm{acc}_{\mathrm{zs}})$, where $\mathrm{acc}_{\mathrm{zs}}$ and $\mathrm{acc}_{\mathrm{ft}}$ denote zero-shot and fine-tuned expert accuracy, respectively (0: zero-shot; 1: expert).
}\label{tab:interference}
\vspace{-0.05in}
\small
    \setlength{\tabcolsep}{12pt}
        \begin{tabular*}{\linewidth}{@{\extracolsep{\fill}}lcc@{}}
        \toprule[1.2pt]
            Coefficient Parameterization
            & Source-Task Only $\uparrow$
            & All-Task Merge $\uparrow$ \\
            \midrule
            Layer $\times$ Task (Shared) Scaling & 0.948 & 0.838 \\
            Component Redistribution  & 0.945 & 0.902 \\
            \bottomrule[1.2pt]
        \end{tabular*}
\vspace{-6pt}
\end{table}

To isolate the effect of within-group allocation from group-level scaling, we first optimize one shared coefficient per layer–task group. We then redistribute the coefficients within each group while constraining their mean to remain at the optimized shared value. This controlled comparison tests whether adjusting relative component weights provides a benefit beyond optimized shared scaling.

\begin{wrapfigure}[21]{r}{0.45\linewidth}
\vspace{-20pt}
\centering
\includegraphics[width=\linewidth]{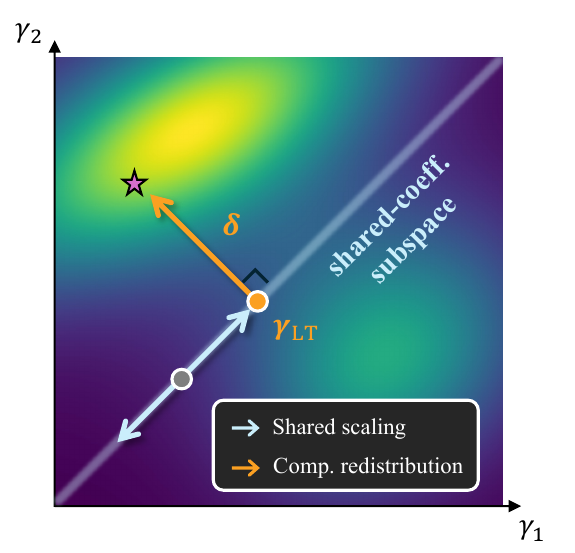}
    \vspace{-0.25in}
    \caption{\small
        Schematic of coefficient adjustment for two components in the same layer--task group. Brighter background regions indicate lower Expert KL. Gray circle: initialization; orange circle: shared-coefficient solution; purple star: after redistribution.
    }\label{fig:subspace}
\end{wrapfigure}

Figure~\ref{fig:subspace} illustrates this controlled comparison.
Let $\mathcal S$ denote the shared-coefficient subspace in which coefficients are equal within each group, and let $\Pi$ be the orthogonal projection onto $\mathcal S$.
Starting from the optimized shared-coefficient solution $\bmgamma_{\mathrm{LT}}$, we learn
$\bmgamma=\bmgamma_{\mathrm{LT}}+\boldsymbol\delta$ subject to $\Pi\boldsymbol\delta=\mathbf{0}$.
Equivalently, $\sum_{j\in\mathcal B_g}\delta_j=0$ for every group $\mathcal B_g$, so the adjustment preserves each group's mean and lies in the orthogonal complement of $\mathcal S$ in coefficient space.
This isolates adjustments unavailable to shared scaling while holding the learned group averages fixed.
The mean-preserving constraint is used only for this analysis, not for our general component-wise optimization.

Table~\ref{tab:interference} shows that redistribution improves All-Task Merge from 0.838 to 0.902, while Source-Task Only remains nearly unchanged (0.948 to 0.945).
The gap narrows from 0.110 to 0.043 (14 and 20 tasks in Appendix~\ref{app:redist}).
These results show that within-group redistribution provides a benefit beyond optimized shared scaling: even after the group-level scale is fixed, the relative allocation of magnitude across components remains important for cross-task compatibility.
\vspace{-3pt}
\section{Experiments}
\vspace{-3pt}

\subsection{Experimental Setup}

\vspace{-0.05in}
\paragraph{Benchmarks and Models.}
Following the standard vision model merging protocol~\citep{base:2025tsv,base:2026esm}, we evaluate our method using CLIP~\citep{model:clip} with three backbones: ViT-B/32, ViT-B/16, and ViT-L/14, on benchmarks comprising 8, 14, and 20 tasks.
The 8-task benchmark comprises Cars, DTD, EuroSAT, GTSRB, MNIST, RESISC45, SUN397, and SVHN.
The 14-task benchmark adds CIFAR100, STL10, Flowers102, Oxford-IIIT Pet, PCAM, and FER2013.
The 20-task benchmark further adds EMNIST, CIFAR10, Food101, FashionMNIST, RenderedSST2, and KMNIST.
Appendix~\ref{app:data} provides dataset references and checkpoint details.

\vspace{-0.05in}
\paragraph{Baselines.}
We group baselines according to the information available during merging.
\emph{Data-free} methods operate only on model parameters or task vectors: Task Arithmetic~\citep{base:2023ta}, TIES-Merging~\citep{base:2023ties}, TSV-M~\citep{base:2025tsv}, Iso-CTS~\citep{base:2025iso}, and TSV-M with SVC~\citep{base:2026svc}.
\emph{Calibration-based} methods, including ESM~\citep{base:2026esm} and Expert Merging++~\citep{base:2026expert}, additionally use a small set of unlabeled calibration inputs.
Since Expert Merging++ was originally evaluated on LLMs and MLLMs, we adapt it to the CLIP-based vision setting.

\begin{table}[t]
\centering
\caption{\small
    Average accuracy (\%) over tasks. In parentheses, normalized accuracy (\%): each task's accuracy divided by that of its fine-tuned expert, averaged over tasks. Calib.\ indicates the use of a calibration set during merging. A dash denotes a reference model.
}
\label{tab:main}
\vspace{-5pt}
\small
\setlength{\tabcolsep}{3pt}
\resizebox{\linewidth}{!}{
    \begin{tabular}{l c ccc ccc ccc}
        \toprule[1.2pt]
        & &
        \multicolumn{3}{c}{\textbf{ViT-B/32}}
        & \multicolumn{3}{c}{\textbf{ViT-B/16}}
        & \multicolumn{3}{c}{\textbf{ViT-L/14}} \\
        \cmidrule(lr){3-5}
        \cmidrule(lr){6-8}
        \cmidrule(lr){9-11}

        \textbf{Method}
                            & \textbf{Calib.}
                            & 8 tasks & 14 tasks & 20 tasks
                            & 8 tasks & 14 tasks & 20 tasks
                            & 8 tasks & 14 tasks & 20 tasks \\
        \midrule

        Zero-shot           & \textemdash
                            & 47.6\hspace{1pt}\scriptsize(54.3)
                            & 56.8\hspace{1pt}\scriptsize(64.1)
                            & 57.5\hspace{1pt}\scriptsize(64.4)
                            & 54.3\hspace{1pt}\scriptsize(59.4)
                            & 60.7\hspace{1pt}\scriptsize(66.2)
                            & 61.6\hspace{1pt}\scriptsize(66.9)
                            & 64.5\hspace{1pt}\scriptsize(69.0)
                            & 68.1\hspace{1pt}\scriptsize(72.7)
                            & 67.6\hspace{1pt}\scriptsize(71.9) \\

        Fine-tuned          & \textemdash
                            & 90.5 & 89.5 & 90.4
                            & 92.6 & 91.6 & 92.4
                            & 94.1 & 93.3 & 94.0 \\
        \midrule

        Task Arithmetic     & \ding{55}
                            & 68.4\hspace{1pt}\scriptsize(75.6)
                            & 64.4\hspace{1pt}\scriptsize(72.0)
                            & 60.8\hspace{1pt}\scriptsize(67.8)
                            & 73.6\hspace{1pt}\scriptsize(79.3)
                            & 69.6\hspace{1pt}\scriptsize(75.6)
                            & 65.3\hspace{1pt}\scriptsize(70.8)
                            & 82.7\hspace{1pt}\scriptsize(87.7)
                            & 78.6\hspace{1pt}\scriptsize(83.8)
                            & 73.2\hspace{1pt}\scriptsize(77.7) \\

        TIES-Merging        & \ding{55}
                            & 72.0\hspace{1pt}\scriptsize(79.6)
                            & 66.7\hspace{1pt}\scriptsize(74.5)
                            & 62.7\hspace{1pt}\scriptsize(69.7)
                            & 77.2\hspace{1pt}\scriptsize(83.2)
                            & 72.0\hspace{1pt}\scriptsize(78.2)
                            & 67.4\hspace{1pt}\scriptsize(73.1)
                            & 84.4\hspace{1pt}\scriptsize(89.7)
                            & 78.4\hspace{1pt}\scriptsize(83.8)
                            & 75.0\hspace{1pt}\scriptsize(79.6) \\

        TSV-M               & \ding{55}
                            & 82.4\hspace{1pt}\scriptsize(90.9)
                            & 78.5\hspace{1pt}\scriptsize(87.5)
                            & 75.8\hspace{1pt}\scriptsize(83.8)
                            & 86.6\hspace{1pt}\scriptsize(93.3)
                            & 83.2\hspace{1pt}\scriptsize(90.6)
                            & 79.9\hspace{1pt}\scriptsize(86.3)
                            & 90.9\hspace{1pt}\scriptsize(96.6)
                            & 87.9\hspace{1pt}\scriptsize(94.1)
                            & 86.7\hspace{1pt}\scriptsize(92.0) \\

        Iso-CTS             & \ding{55}
                            & 82.5\hspace{1pt}\scriptsize(91.2)
                            & 79.5\hspace{1pt}\scriptsize(88.6)
                            & 76.7\hspace{1pt}\scriptsize(84.8)
                            & 88.6\hspace{1pt}\scriptsize(95.6)
                            & 84.6\hspace{1pt}\scriptsize(92.0)
                            & 81.2\hspace{1pt}\scriptsize(87.8)
                            & 92.7\hspace{1pt}\scriptsize(98.5)
                            & 89.4\hspace{1pt}\scriptsize(95.6)
                            & 89.1\hspace{1pt}\scriptsize(94.6) \\

        TSV-M w/ SVC        & \ding{55}
                            & 83.1\hspace{1pt}\scriptsize(91.8)
                            & 78.9\hspace{1pt}\scriptsize(87.9)
                            & 76.1\hspace{1pt}\scriptsize(84.0)
                            & 87.3\hspace{1pt}\scriptsize(94.1)
                            & 83.7\hspace{1pt}\scriptsize(91.2)
                            & 80.7\hspace{1pt}\scriptsize(87.2)
                            & 91.3\hspace{1pt}\scriptsize(97.0)
                            & 88.6\hspace{1pt}\scriptsize(94.8)
                            & 87.6\hspace{1pt}\scriptsize(93.0) \\
        \midrule

        Expert Merging++    & \ding{51}
                            & 82.7\hspace{1pt}\scriptsize(91.3)
                            & 80.4\hspace{1pt}\scriptsize(89.6)
                            & 81.0\hspace{1pt}\scriptsize(89.4)
                            & 86.0\hspace{1pt}\scriptsize(92.7)
                            & 83.5\hspace{1pt}\scriptsize(91.0)
                            & 83.8\hspace{1pt}\scriptsize(90.6)
                            & 90.6\hspace{1pt}\scriptsize(96.3)
                            & 88.4\hspace{1pt}\scriptsize(94.7)
                            & 89.1\hspace{1pt}\scriptsize(94.7) \\

        ESM                 & \ding{51}
                            & 85.2\hspace{1pt}\scriptsize(94.3)
                            & 82.4\hspace{1pt}\scriptsize(92.1)
                            & 80.5\hspace{1pt}\scriptsize(89.0)
                            & 89.1\hspace{1pt}\scriptsize(96.2)
                            & 86.4\hspace{1pt}\scriptsize(94.3)
                            & 84.1\hspace{1pt}\scriptsize(91.0)
                            & 92.5\hspace{1pt}\scriptsize(98.4)
                            & 89.9\hspace{1pt}\scriptsize(96.3)
                            & 89.6\hspace{1pt}\scriptsize(95.3) \\

        \rowcolor{ourrow}
        Ours                & \ding{51}
                            & \textbf{88.2}\hspace{1pt}\scriptsize(\textbf{97.5})
                            & \textbf{86.2}\hspace{1pt}\scriptsize(\textbf{96.1})
                            & \textbf{86.6}\hspace{1pt}\scriptsize(\textbf{95.7})
                            & \textbf{90.6}\hspace{1pt}\scriptsize(\textbf{97.8})
                            & \textbf{88.6}\hspace{1pt}\scriptsize(\textbf{96.6})
                            & \textbf{89.2}\hspace{1pt}\scriptsize(\textbf{96.5})
                            & \textbf{93.3}\hspace{1pt}\scriptsize(\textbf{99.2})
                            & \textbf{92.0}\hspace{1pt}\scriptsize(\textbf{98.6})
                            & \textbf{92.6}\hspace{1pt}\scriptsize(\textbf{98.4}) \\
        \bottomrule[1.2pt]
    \end{tabular}
}
\end{table}

\vspace{-0.05in}
\paragraph{Implementation Details.}
Unless otherwise specified, each task uses a calibration set of 256 unlabeled inputs sampled from the validation set and split into optimization and holdout subsets.
We initialize all component coefficients as $\gamma_{j}=1$, and jointly optimize them using Adam~\citep{model:adam} with a learning rate of $1\times10^{-2}$, temperature $\tau=4$, and a mini-batch size of $32$ (Appendix~\ref{app:imple}).
Our method fixes $\alpha=1$ throughout without searching over $\alpha$.
For TSV-M and ESM, we select $\alpha$ using labeled validation inputs, following the validation-based tuning procedures described in the original papers~\citep{base:2025tsv,base:2026esm}.
We apply the same search to Expert Merging++.
All calibration-based experiments are repeated three times with independently sampled calibration sets, and we report the mean.
Unless otherwise noted, experiments are conducted on a single NVIDIA B200 GPU.

\subsection{Results and Analysis}

\paragraph{Main Results.}
Table~\ref{tab:main} reports absolute and normalized accuracy across three CLIP backbones and 8, 14, and 20 tasks.
Our method achieves the highest accuracy in all nine settings, and its margin over the strongest baseline increases with task count for each backbone.
This trend is consistent with increased cross-task interactions in larger merges: our objective jointly optimizes all component coefficients across tasks and layers against the expert predictions.
It retains $95.7$--$99.2\%$ of the corresponding fine-tuned expert accuracy across all settings.
{\revcolor 
Test-time adaptation methods~\citep{related:2026adarank, related:2026swim} are not directly comparable because they optimize on test inputs; we evaluate them under our protocol in Table~\ref{tab:tta}.
}

\paragraph{Ablation of Design Choices.}
Figure~\ref{fig:layer} illustrates the {\revcolor four} coefficient-sharing granularities.
Table~\ref{tab:axes} ablates coefficient granularity, objective, and optimization strategy on ViT-B/32.
Accuracy improves as coefficient sharing becomes finer, reaching its highest level with per-component coefficients.
{\revcolor 
To test whether finer granularity helps simply because it adds coefficients, \emph{Per Parameter Chunk} keeps the number of coefficients equal to that of per-component reweighting}
\begin{wraptable}[42]{r}{0.45\linewidth}
    \centering
    \scriptsize
    \caption{\small
        Ablation on ViT-B/32 (average absolute accuracy, \%). Each block varies one design choice while fixing the others to our default setting: per-component coefficients, Expert KL, and joint optimization.
        \#Coef.\ is the number of learned coefficients, where $T$ is the number of tasks.
        The number of retained components is about 36K at every task count, since each weight matrix retains $\lfloor r/T\rfloor$ components per task and thus at most $r$ in total.
    }\label{tab:axes}
    \vspace{-4pt}
    \setlength{\tabcolsep}{3pt}
    \begin{tabular*}{\linewidth}{@{\extracolsep{\fill}}l>{}cccc@{}}
        \toprule[1.2pt]
        & & \multicolumn{3}{c}{\# tasks} \\
        \cmidrule(l){3-5}
        \textbf{Method} & \#Coef. & 8 & 14 & 20 \\
        \midrule
        \rowcolor{gain}
        \multicolumn{5}{@{}l}{\textit{Granularity}} \\
        Global                  & 1             & 82.23 & 78.20 & 75.71 \\
        Per Layer               & 48            & 84.73 & 81.56 & 80.15 \\
        Per Layer $\times$ Task & $48\times T$  & 85.91 & 83.68 & 83.73 \\
        Per Parameter chunk     & $\approx$36K  & 87.05 & 84.22 & 84.56 \\
        Per Component (Ours)    & $\approx$36K  & \textbf{88.23} & \textbf{86.15} & \textbf{86.64} \\
        \midrule
        \rowcolor{gain}
        \multicolumn{5}{@{}l}{\textit{Objective}} \\
        Entropy min.            &               & 77.81 & 72.67 & 66.87 \\
        GT-label CE             &               & 87.91 & 85.33 & 85.84 \\
        Expert KL (Ours)        &               & \textbf{88.23} & \textbf{86.15} & \textbf{86.64} \\
        \midrule
        \rowcolor{gain}
        \multicolumn{5}{@{}l}{\textit{Optimization}} \\
        Per-task independent    &               & 76.00 & 62.15 & 46.42 \\
        Block-alternating       &               & \textbf{88.32} & 86.12 & 86.59 \\
        Joint (Ours)            &               & 88.23 & \textbf{86.15} & \textbf{86.64} \\
        \bottomrule[1.2pt]
    \end{tabular*}
    \vspace{4pt}

    \caption{\small
        Spearman correlations of $\sigma_j$ with $\gamma_j^*$ and $\gamma_j^*\sigma_j$, computed within and averaged across layer--task groups on ViT-B/32.
    }\label{tab:spearman}
    \vspace{-4pt}
        \begin{tabular*}{\linewidth}{@{\extracolsep{\fill}}lccc@{}}
            \toprule[1.2pt]
            & 8 tasks & 14 tasks & 20 tasks \\
            \midrule
            Spearman($\sigma_j$,$\gamma_j^*$)
            & $-0.070$ & $-0.094$ & $-0.099$ \\
            Spearman($\sigma_j$,$\gamma_j^*\sigma_j$)
            & 0.242 & 0.162 & 0.141 \\
            \bottomrule[1.2pt]
        \end{tabular*}
    \vspace{4pt}

    \caption{\small
        AdaRank and SWIM-Merging evaluated under our calibration protocol on ViT-B/32 (average absolute accuracy, \%).
        Both minimize entropy on the same 256 unlabeled calibration inputs per task without test inputs, whereas in their original setting both adapt on the test set.
    }\label{tab:tta}
    \vspace{-4pt}
    \setlength{\tabcolsep}{3pt}
    \begin{tabular*}{\linewidth}{@{\extracolsep{\fill}}lccc@{}}
        \toprule
        \textbf{Method} & 8 tasks & 14 tasks & 20 tasks \\
        \midrule
        \rowcolor{gain}
        \multicolumn{4}{@{}l}{\textit{Transferred to our protocol}} \\
        AdaRank       & 83.5 & 78.2 & 73.2 \\
        SWIM-Merging  & 80.5 & 72.3 & 63.2 \\
        \midrule
        Ours          & \textbf{88.2} & \textbf{86.2} & \textbf{86.6} \\
        \bottomrule
    \end{tabular*}
\end{wraptable}

\leavevmode{\revcolor but assigns them to contiguous chunks of entries in each merged weight matrix instead of to spectral components, following Expert Merging++.
}

\leavevmode{\revcolor 
Parameter chunks also outperform layer--task scaling, so part of the improvement comes from the finer control that more coefficients afford.
Spectral components nevertheless remain the most accurate at every task count, and their margin over chunks widens as more tasks are merged, indicating that the gain is not a matter of the number of coefficients alone: the directions on which the coefficients act matter as well.
}
Expert KL outperforms entropy minimization and yields slightly higher accuracy than ground-truth cross-entropy, showing that expert predictions provide an effective label-free calibration signal. 
Per-task independent optimization degrades sharply as task count increases.
Block-alternating optimization, which cycles through the 12 residual blocks and updates one block's coefficients, achieves accuracy comparable to joint optimization but requires more than $8\times$ as much optimization time.
We therefore use joint optimization as the default to account for cross-task component effects while remaining computationally efficient.

\vspace{-0.05in}
\paragraph{Relationship to the Singular-value Spectrum.}
Table~\ref{tab:spearman} shows weak average within-group Spearman correlations between the original singular values $\sigma_j$ and learned coefficients $\gamma_j^*$.
The correlations between the original singular values $\sigma_j$ and reweighted magnitudes $\gamma_j^*\sigma_j$ are also low, indicating that reweighting substantially changes the original spectral ordering.

\vspace{-0.05in}
\paragraph{Choice of Orthogonal Basis.}
Table~\ref{tab:basis} compares three orthogonal basis constructions with the same number of trainable component coefficients.
\emph{Sum task vectors, then SVD} applies SVD to the summed task update, yielding components without an explicit source-task assignment.
\emph{Per-task SVD + QR} concatenates the retained singular vectors of each task and orthonormalizes them by QR decomposition, with column signs aligned to the corresponding input vectors.
\emph{Per-task SVD + Polar} uses the same concatenation and extracts its orthogonal polar factor, the matrix with orthonormal columns closest to it in Frobenius norm, following TSV-M.

Coefficient learning improves performance under all three constructions.
The polar basis achieves the highest accuracy across all evaluated task counts and calibration set sizes.
With 256 calibration inputs per task, its margin over the strongest alternative increases with task count.
It also shows the smallest accuracy drop when the calibration set is reduced from 256 to 32 inputs per task.
These results support our choice of the polar basis.

{\revcolor 
\paragraph{Test-time Adaptation Methods under Our Protocol.}
AdaRank and SWIM-Merging optimize on unlabeled test inputs, so their reported numbers are not comparable with ours.
Table~\ref{tab:tta} evaluates both with their objective and reweighting unit transferred to our protocol, replacing test inputs with the same 256 calibration inputs per task.
AdaRank learns binary masks over task-attributed components and SWIM-Merging learns one coefficient per singular value of the Task Arithmetic merge, both by entropy minimization.
Both methods fall below ours.
The result matches the entropy row of Table~\ref{tab:axes}.
With a few hundred calibration inputs and no access to the test distribution, entropy minimization gives little information about which expert the merged model should match, whereas Expert KL provides that signal directly.
}

\begin{table}[t]
\centering
\captionof{table}{\small
    Basis ablation on ViT-B/32 (average absolute accuracy, \%). $\bmgamma=\mathbf{1}$ denotes coefficients fixed at initialization; 32, 128, and 256 denote results after coefficient learning with that many calibration inputs per task.
}\label{tab:basis}
\vspace{-5pt}
\scriptsize
\setlength{\tabcolsep}{6pt}
        \begin{tabular*}{\linewidth}{@{\extracolsep{\fill}}l cccc cccc cccc@{}}
        \toprule[1pt]
        & \multicolumn{4}{c}{8 tasks} & \multicolumn{4}{c}{14 tasks} & \multicolumn{4}{c}{20 tasks} \\
        \cmidrule(lr){2-5} \cmidrule(lr){6-9} \cmidrule(lr){10-13}
        Basis & $\bmgamma{=}\mathbf{1}$ & 32 & 128 & 256 & $\bmgamma{=}\mathbf{1}$ & 32 & 128 & 256 & $\bmgamma{=}\mathbf{1}$ & 32 & 128 & 256 \\
        \midrule
        Sum task vectors, then SVD   
        & 25.2 & 84.4 & 86.9 & 87.4 & 9.2 & 78.6 & 83.9 & 84.8 & 10.7 & 44.7 & 83.2 & 84.5 \\
        Per-task SVD + QR
        & 70.7 & 81.2 & 85.1 & 86.0 & 71.2 & 79.6 & 82.8 & 83.8 & 70.8 & 77.6 & 81.6 & 82.3 \\
        Per-task SVD + Polar
        & 82.4 & \textbf{86.4} & \textbf{87.6} & \textbf{88.2} & 78.3 & \textbf{83.9} & \textbf{85.6} & \textbf{86.2} & 75.4 & \textbf{84.3} & \textbf{86.1} & \textbf{86.6} \\
        \bottomrule[1pt]
        \end{tabular*}
\end{table}

\begin{figure}[t]
\centering
\vspace{-0.1in}
\includegraphics[width=0.95\linewidth]{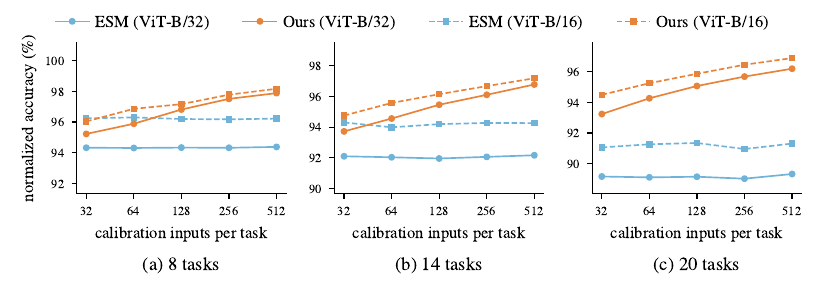}
\vspace{-0.2in}
    \captionof{figure}{\small
        Normalized accuracy as the number of calibration inputs per task varies. Each point is the mean of three runs with independently sampled calibration sets.
    }\label{fig:num_calib}
\vspace{-0.1in}
\end{figure}

\begin{wrapfigure}[17]{r}{0.45\linewidth}
    \centering
    \vspace{-15pt}
    \includegraphics[width=\linewidth]{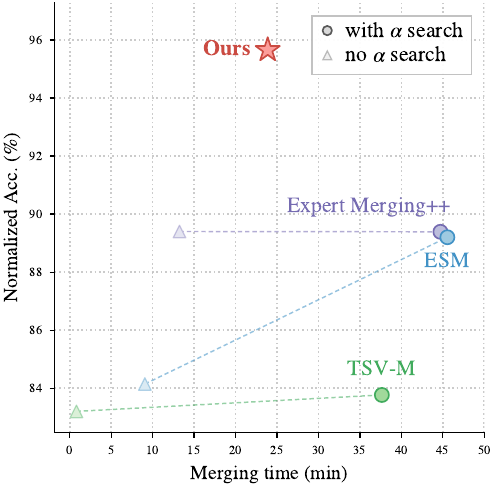}
    \vspace{-0.21in}
    \caption{\small
        Merging cost versus accuracy on ViT-B/32 with 20 tasks, evaluated on a single NVIDIA RTX PRO 6000 GPU. The upper left is better.
    }
    \label{fig:acc_cost}
\end{wrapfigure}

\vspace{-0.05in}
\paragraph{Calibration Data Efficiency.}
Our method outperforms ESM in all evaluated settings except on ViT-B/16 with 8 tasks and 32 calibration inputs per task (Figure~\ref{fig:num_calib}).
Its performance improves with larger calibration sets, whereas ESM shows little change across calibration budgets.

\vspace{-0.05in}
\paragraph{Merging Cost.}
For baselines that tune a global merge coefficient $\alpha$, the search requires labeled validation inputs and dominates the merging time.
Our method uses no search over $\alpha$ and achieves higher accuracy than the baselines with $\alpha$ search (Figure~\ref{fig:acc_cost}).
Omitting the search and fixing $\alpha=1$ reduces ESM's merging cost but lowers its accuracy.

\subsection{Extension to Language Models}

\paragraph{Benchmark and Setup.}
We merge the five domain experts released by MergeBench~\citep{llm:mergebench} for each of two base models, Llama-3.2-3B and Llama-3.2-3B-Instruct~\citep{model:llama3}.
Each domain score averages the primary metrics of its benchmarks, and the overall score averages the five domain scores.
We apply the same component-wise reweighting to the attention and MLP matrices with $\alpha=1$, matching expert next-token distributions at response positions on up to 256 calibration inputs per domain; reference responses serve only as conditioning context, not as targets.
We compare against Task Arithmetic, TSV-M, Expert Merging~\citep{base:2026expert}, TSV-M with OrthoMerge-C~\citep{llm:orthomerge}, and SAIM~\citep{llm:saim}, {\revcolor and report the mean of our method over three runs with independently sampled calibration sets} (Appendix~\ref{app:calib_variability}).

\vspace{-0.05in}
\paragraph{Results.}
Tables~\ref{tab:llm-main} and~\ref{tab:llm-instruct} report the MergeBench results.
Among the evaluated merging methods, ours achieves the highest average score under both initializations.
For Llama-3.2-3B, it reaches 46.30 compared with 43.38 for the strongest baseline, SAIM, with the largest gains in instruction following, mathematics, and safety; for Llama-3.2-3B-Instruct, it reaches 64.10 compared with 63.33 for TSV-M.
It also achieves the highest instruction-following and mathematics scores under both, while the best-performing methods for coding and multilingual understanding vary across settings.
\vspace{-0.06in}

\begin{table}[t]
\centering
\caption{\small
    MergeBench domain scores (\%) for merging five experts fine-tuned from Llama-3.2-3B. Avg.\ is the arithmetic mean of the five domain scores.
}\label{tab:llm-main}
\vspace{-0.07in}
\small
\setlength{\tabcolsep}{8pt}
    \begin{tabularx}{\linewidth}{l YYYYY | Y}
        \toprule[1.2pt]
        \textbf{Method} & Instruction & Math & Coding & Multilingual & Safety & Avg. \\
        \midrule
        Llama-3.2-3B            & 6.84  & 29.72 & 27.17 & 40.69 & 27.72 & 26.43 \\
        Individual experts      & 38.26 & 60.58 & 43.90 & 41.69 & 76.21 & 52.13 \\
        \midrule
        Task Arithmetic         & 24.95 & 50.49 & 41.29 & \textbf{42.33} & 45.56 & 40.92 \\
        TSV-M                   & 18.30 & 54.74 & 40.44 & 42.11 & 48.07 & 40.73 \\
        Expert Merging          & 22.92 & 53.68 & 40.23 & 42.31 & 44.76 & 40.78 \\
        TSV-M w/ OrthoMerge-C   & 21.07 & 55.95 & \textbf{41.69} & 42.21 & 46.64 & 41.51 \\
        SAIM                    & 32.72 & 57.32 & 38.18 & 41.04 & 47.66 & 43.38 \\
        \rowcolor{ourrow}
        Ours                    & \leavevmode\revcolor \textbf{35.38} & \leavevmode\revcolor \textbf{62.01} & \leavevmode\revcolor 39.19 & \leavevmode\revcolor 41.73
                                & \leavevmode\revcolor \textbf{53.18} & \leavevmode\revcolor \textbf{46.30} \\
        \bottomrule[1.2pt]
    \end{tabularx}
    \vspace{-0.05in}
\end{table}

\begin{table}[t]
\centering
\caption{\small
    MergeBench domain scores (\%) for merging five experts fine-tuned from Llama-3.2-3B-Instruct. Avg.\ is the arithmetic mean of the five domain scores.
}\label{tab:llm-instruct}
\vspace{-0.07in}
\small
\setlength{\tabcolsep}{8pt}
    \begin{tabularx}{\linewidth}{l YYYYY | Y}
        \toprule[1.2pt]
        \textbf{Method} & Instruction & Math & Coding & Multilingual & Safety & Avg. \\
        \midrule
        Llama-3.2-3B-Instruct   & 50.65 & 64.97 & 46.85 & 41.68 & 94.63 & 59.76 \\
        \midrule
        Task Arithmetic         & 42.14 & 73.24 & 52.93 & 41.99 & 93.19 & 60.70 \\
        TSV-M                   & 52.87 & 75.06 & 52.37 & 42.00 & 94.33 & 63.33 \\
        Expert Merging          & 44.92 & 73.92 & \textbf{53.16} & \textbf{42.21} & 92.81 & 61.40 \\
        TSV-M w/ OrthoMerge-C   & 52.68 & 74.83 & 52.31 & 41.41 & \textbf{95.07} & 63.26 \\
        SAIM                    & 46.21 & 71.95 & 50.98 & 41.11 & 92.25 & 60.50 \\
        \rowcolor{ourrow}
        Ours                    & \leavevmode\revcolor \textbf{56.25} & \leavevmode\revcolor \textbf{75.41} & \leavevmode\revcolor 52.23 & \leavevmode\revcolor 41.97 & \leavevmode\revcolor 94.62 & \leavevmode\revcolor \textbf{64.10} \\
        \bottomrule[1.2pt]
    \end{tabularx}
    \vspace{-0.05in}
\end{table}

\section{Conclusion}\label{sec:conclusion}

Cross-task orthogonalization leaves expert discrepancy, and spectral components within the same layer–task group have heterogeneous cross-task effects.
We address this with spectral component-wise reweighting for expert alignment in a fixed orthogonal basis.
Mean-preserving redistribution supports the benefit of adjusting relative component weights, and our method achieves the highest average performance among the evaluated merging methods across nine vision and two language-model settings.

\textbf{Limitations and Future Work.}
Our approach requires task-specific calibration inputs and access to expert predictions{\revcolor
, and our language-model experiments are limited to 3B-parameter models.} Future work should reduce these requirements{\revcolor, evaluate larger models,} and investigate robustness to calibration--deployment distribution shifts {\revcolor beyond the synthetic corruptions in Appendix~\ref{app:corruption}.}
Another direction is to learn orthogonality-preserving rotations of the spectral directions jointly with their coefficients.

\bibliography{Sec/references}
\bibliographystyle{iclr2027_conference} %

\clearpage
\appendix
\section{Experimental Setup and Implementation Details}

\subsection{Vision Datasets and Checkpoints}\label{app:data}

\paragraph{Datasets.}
The original references for the vision datasets are listed below.
The 14- and 20-task benchmarks cumulatively add datasets to the preceding benchmark.

\begin{itemize}[itemsep=1mm,parsep=1pt,topsep=0pt,leftmargin=1.5em]
    \item \textbf{8 tasks:}
        Cars~\citep{data:cars},
        DTD~\citep{data:dtd},
        EuroSAT~\citep{data:eurosat},
        GTSRB~\citep{data:gtsrb},
        MNIST~\citep{data:mnist},
        RESISC45~\citep{data:resisc45},
        SUN397~\citep{data:sun397}, and
        SVHN~\citep{data:svhn}.

    \item \textbf{14 tasks:}
        The 8-task benchmark plus
        CIFAR100~\citep{data:cifar},
        STL10~\citep{data:stl10},
        Flowers102~\citep{data:flowers102},
        Oxford-IIIT Pet~\citep{data:oxfordiiitpet},
        PCAM~\citep{data:pcam}, and
        FER2013~\citep{data:fer2013}.

    \item \textbf{20 tasks:}
        The 14-task benchmark plus
        EMNIST~\citep{data:emnist},
        CIFAR10~\citep{data:cifar},
        Food101~\citep{data:food101},
        FashionMNIST~\citep{data:fashionmnist},
        RenderedSST2~\citep{data:renderedsst2}, and
        KMNIST~\citep{data:kmnist}.
\end{itemize}

\paragraph{Checkpoints.}
All methods use the same fine-tuned checkpoints released by \citet{model:tall}.
Normalized accuracy is computed by dividing, for each task, the merged model's test accuracy by the test accuracy of the corresponding fine-tuned expert checkpoint, and then averaging these ratios across tasks.
Published absolute accuracies are not directly comparable when different fine-tuned checkpoints are used.
For example, the average fine-tuned accuracy on ViT-B/32 with 8 tasks is 90.5\% in our setting and in SVC, whereas Iso-CTS and ESM use checkpoints with an average accuracy of 92.8\%.
We therefore rerun all baselines using our checkpoints rather than quoting their published results, ensuring that all methods in Table~\ref{tab:main} are evaluated from the same fine-tuned experts.
For cross-paper comparison, we report normalized accuracy to account for differences in fine-tuned expert performance.
For DTD on ViT-B/32, we re-evaluate the released checkpoint and use its measured accuracy of 78.99\%, as the value in \texttt{nonlinear\_ft\_accuracies.json} is inconsistent with the checkpoint.

\subsection{Vision Implementation details}\label{app:imple}

\vspace{-0.05in}
\paragraph{Calibration Inputs and Early Stopping.}
For each task, we sample calibration inputs from the validation set and partition them into disjoint optimization and holdout subsets.
Given a budget of $N$ inputs per task, the holdout size $m$ and the optimization size $n$ are defined as
\begin{equation}
    m=\min\!\left(\frac{N}{4},\,32\right),\qquad n=N-m
    ,
\end{equation}
\begin{wraptable}[10]{r}{0.25\linewidth}
    \vspace{-8pt}
    \centering
    \caption{Calibration split per task for each budget $N$.}\label{tab:calib_split}
\vspace{-5pt}
    \begin{tabularx}{\linewidth}{Y|YY}
        \toprule[1.2pt]
        $N$ & $n$ & $m$ \\
        \midrule
        32  & 24  & 8  \\
        64  & 48  & 16 \\
        128 & 96  & 32 \\
        256 & 224 & 32 \\
        512 & 480 & 32 \\
        \bottomrule[1.2pt]
    \end{tabularx}

\end{wraptable}
such that one quarter of the calibration budget is reserved for early stopping when $N\leq128$, while the holdout size is capped at 32 for larger budgets.
Table~\ref{tab:calib_split} lists the resulting splits.
Unless otherwise stated, we use $N=256$, yielding $n=224$ optimization inputs and $m=32$ holdout inputs per task.

We evaluate the holdout Expert KL every 40 optimization steps, and treat any strict decrease as an improvement.
Optimization stops after 40 consecutive evaluations without improvement, corresponding to 1,600 optimization steps, with a maximum of 8,000 steps.
We retain the coefficients from the step with the lowest holdout Expert KL rather than those from the final optimization step.

\vspace{-0.05in}
\paragraph{Temperature.}
Expert KL is computed at temperature $\tau$, applied to both the expert and the
merged model.
As shown in Table~\ref{tab:tau}, accuracy peaks at $\tau=4$ for every task count and the margin over $\tau=1$ grows with
the number of tasks, so we use $\tau=4$ throughout the vision experiments.

\vspace{-0.05in}
\paragraph{Full-batch vs. Mini-batch.}
Mini-batch updates use a fixed number of inputs per task from the optimization subsets, whereas full-batch updates use all inputs in those subsets.
With 32 inputs per task, mini-batch optimization matches the accuracy of full-batch optimization at about one-third of the computation time, and batch sizes of 32 and 64 perform similarly (Table~\ref{tab:minibatch}).
We therefore use a batch size of $32$ per task.

\begin{figure}[t]
\centering

\begin{minipage}[t][5.2cm][t]{0.48\linewidth}
    \vspace{0pt}
    \centering
    \captionof{table}{
        Temperature ablation on ViT-B/32 with $512$ calibration inputs per task. Absolute accuracy (\%) is reported with normalized accuracy (\%) in parentheses.
    }
    \label{tab:tau}
    \vspace{-5pt}
    \small
        \begin{tabular*}{\linewidth}{@{\extracolsep{\fill}}c ccc@{}}
            \toprule[1.2pt]
            $\tau$ & 8 tasks & 14 tasks & 20 tasks \\
            \midrule
            1
            & 87.84~\scriptsize(97.08)
            & 85.31~\scriptsize(95.19)
            & 82.78~\scriptsize(91.75) \\

            2
            & 88.11~\scriptsize(97.40)
            & 86.24~\scriptsize(96.26)
            & 84.10~\scriptsize(93.17) \\

            \textbf{4}
            & \textbf{88.56}~\scriptsize(\textbf{97.89})
            & \textbf{86.73}~\scriptsize(\textbf{96.78})
            & \textbf{87.10}~\scriptsize(\textbf{96.20}) \\

            8
            & 88.14~\scriptsize(97.37)
            & 86.05~\scriptsize(95.96)
            & 84.64~\scriptsize(93.68) \\
            \bottomrule[1.2pt]
        \end{tabular*}
\end{minipage}
\hfill
\begin{minipage}[t][5.2cm][t]{0.48\linewidth}
    \vspace{0pt}
    \centering
    \captionof{table}{
        Effect of optimization batch size on ViT-B/32 with 8 tasks. Absolute accuracy (normalized accuracy) is reported in percent. All results, including time, are measured on a single NVIDIA RTX PRO 6000 GPU.
    }
    \label{tab:minibatch}
    \vspace{-5pt}
    \footnotesize
    \setlength{\tabcolsep}{3pt}
        \begin{tabular*}{\linewidth}{@{\extracolsep{\fill}}l cc@{}}
            \toprule[1.2pt]
            Sampling & Acc. (Norm.) & Time (min) \\
            \midrule
            Mini-batch, $32$ per task
            & \textbf{88.29} (\textbf{97.60})
            & \textbf{20.7} \\

            Mini-batch, $64$ per task
            & \textbf{88.29} (\textbf{97.60})
            & 26.0 \\

            Full batch
            & 88.09 (97.29)
            & 61.1 \\
            \bottomrule[1.2pt]
        \end{tabular*}
\end{minipage}
\vspace{-35pt}
\end{figure}

\subsection{Language Model Setup}\label{app:llm}

\paragraph{Objective and Optimization.}
Calibration inputs come from the MergeBench validation split, and 12.5\% of them are held out for model selection.
We remove the 64 padded vocabulary entries of the experts and renormalize their distributions over the base vocabulary.
The training loss sums the token-level KL over the response positions of each sequence, averages it over sequences, and sums it over domains; the holdout Expert KL used for model selection averages over tokens.
We initialize all coefficients as $\gamma_j=1$ and optimize them jointly with Adam (learning rate $10^{-2}$), using temperature $\tau=1$.
We train for at most 2,000 steps and keep the coefficients with the lowest holdout Expert KL, evaluated every 20 steps.
We use the MergeBench benchmarks and follow the metric choices of OrthoMerge~\citep{llm:orthomerge}.

\paragraph{Baselines.}
Task Arithmetic uses $\lambda=0.4$ from the MergeBench release, and TSV-M uses $\alpha=1$.
OrthoMerge-C uses the authors' released code, and SAIM uses its released merging operator ported to MergeBench, both with default settings.
We reimplement Expert Merging, whose public code supports only InternVL, with one coefficient per parameter tensor for each expert, using the same calibration data and KL term as ours together with its intermediate hidden-state loss.
Its chunked extension did not change the merged weights, so we report it as Expert Merging.

\section{Additional Experiments and Analyses}

\subsection{Heterogeneous Component Effects}\label{app:heterogeneous}

We extend the analysis in Section~\ref{sec:heterogeneous} to all eight source tasks on ViT-B/32.
Let $\mathcal{L}_t$ denote Expert KL averaged over the inputs of task $t$, and let $s(j)$ denote the source task of spectral component $j$.
At the orthogonalized merge $\bmgamma=\mathbf{1}$, we define
\begin{equation}
    b_j^{\mathrm{own}}
    =
    -\frac{1}{T}
    \left.
    \frac{\partial \mathcal{L}_{s(j)}}{\partial \gamma_j}
    \right|_{\bmgamma=\mathbf{1}},
    \qquad
    b_j^{\mathrm{other}}
    =
    -\frac{1}{T}
    \left.
    \sum_{t\neq s(j)}
    \frac{\partial \mathcal{L}_t}{\partial \gamma_j}
    \right|_{\bmgamma=\mathbf{1}}.
\end{equation}
Positive values indicate that a small increase in $\gamma_j$ reduces the corresponding Expert KL.
Both contributions are scaled by $1/T$, so their sum equals the negative derivative of the task-averaged objective.

\begin{figure}[h]
    \centering
    \includegraphics[width=0.9\linewidth]{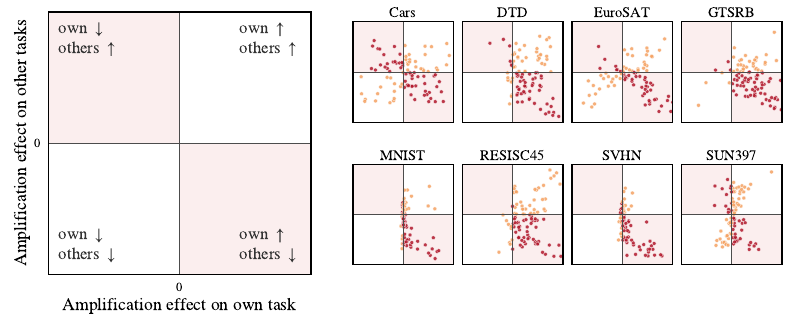}
    \caption{
        Effects of increasing spectral component coefficients on source-task and aggregated other-task Expert KL at $\bmgamma=\mathbf{1}$. Each panel shows one source task; each point represents one component. Shaded regions indicate opposing effects.
    }\label{fig:sensitivity_T8}
\end{figure}

Figure~\ref{fig:sensitivity_T8} plots these contributions for components from each source task.
The shaded quadrants contain components whose amplification reduces source-task Expert KL while increasing aggregated other-task Expert KL, or vice versa.
Such opposing effects occur in all eight panels, extending the observation beyond Cars.
The distributions also vary across source tasks.
These results support examining component-specific adjustments, although the local effects at $\bmgamma=\mathbf{1}$ do not determine the coefficients learned through joint optimization.

\subsection{Within-Group Component Redistribution}\label{app:redist}

We extend the analysis in Section~\ref{sec:subspace} to 14 and 20 tasks and provide per-task results for the 8-task setting, using the same evaluation protocol.
The per-task and task-averaged recovered fractions are
\begin{equation}
    R_t =
    \frac{\mathrm{acc}_t-\mathrm{acc}_{t,\mathrm{zs}}}
    {\mathrm{acc}_{t,\mathrm{ft}}-\mathrm{acc}_{t,\mathrm{zs}}},
    \qquad
    \bar{R}=\frac{1}{T}\sum_{t=1}^{T}R_t
    .
\end{equation}

Table~\ref{tab:interference_extended} reports results across task counts.
Mean-preserving component redistribution improves All-Task Merge performance over layer--task sharing
in all three settings.

Table~\ref{tab:interference_pertask} reports the 8-task results.
Redistribution improves All-Task Merge performance on every task, with the largest gain on SUN397.
Source-Task Only performance changes in both directions across tasks, while its average remains nearly unchanged.

\begin{table}[t]
\centering
\caption{
    Task-averaged recovered fractions on ViT-B/32. Each cell reports Source-Task Only / All-Task Merge.
}\label{tab:interference_extended}
\vspace{-0.05in}
\small
        \begin{tabular*}{\linewidth}{@{\extracolsep{\fill}}lccc@{}}
        \toprule[1.2pt]
            Coefficient Parameterization    & 8 tasks       & 14 tasks      & 20 tasks      \\
            \midrule
            Layer $\times$ Task Scaling & 0.948 / 0.838 & 0.966 / 0.936 & 0.933 / 0.926 \\
            Component Redistribution  & 0.945 / 0.902 & 0.968 / 0.956 & 0.940 / 0.951 \\
            \bottomrule[1.2pt]
        \end{tabular*}
\end{table}

\begin{table}[t]
    \centering
    \caption{
        Per-task recovered fractions on ViT-B/32 with 8 tasks. Each cell reports Source-Task Only / All-Task Merge.
    }\label{tab:interference_pertask}
\scriptsize
\setlength{\tabcolsep}{2pt}
        \begin{tabular*}{\linewidth}{@{\extracolsep{\fill}}lcccccccc@{}}
            \toprule
             & Cars & DTD & EuroSAT & GTSRB & MNIST & RESISC45 & SVHN & SUN397 \\
            \midrule
            Layer $\times$ Task & 0.928 / 0.758 & 0.972 / 0.895 & 0.925 / 0.890 & 0.973 / 0.969 & 0.969 / 0.978 & 0.969 / 0.904 & 0.908 / 0.892 & 0.941 / 0.416 \\
            Redistribution & 0.906 / 0.830 & 1.008 / 0.946 & 0.907 / 0.908 & 0.973 / 0.979 & 0.962 / 0.985 & 0.955 / 0.939 & 0.899 / 0.944 & 0.952 / 0.683 \\
            \bottomrule
        \end{tabular*}
\end{table}

\subsection{Coefficient Constraints}\label{app:coeff}

We compare four coefficient domains while holding the remaining experimental settings fixed: $\{0,1\}$ permits binary selection; $[0,1]$ permits continuous suppression; $[0,\infty)$ permits both suppression and amplification; and $\mathbb{R}$ additionally permits sign reversal.

\begin{wraptable}[11]{r}{0.4\linewidth}
    \vspace{-5pt}
    \centering
    \caption{
    Coefficient constraint ablation on ViT-B/32. Values report normalized accuracy (\%); all other experimental settings are held fixed.
}
\label{tab:coeff}
\scriptsize
\setlength{\tabcolsep}{3pt}
    \begin{tabular*}{\linewidth}{@{\extracolsep{\fill}}l ccc@{}}
        \toprule[1.2pt]
                                & 8 tasks & 14 tasks & 20 tasks \\
        \midrule
        $\{0,1\}$ (selection)   & 95.27 & 93.51 & 92.97 \\
        $[0,1]$ (suppression)   & 95.14 & 93.61 & 93.13 \\
        $\mathbb{R}$            & 97.49 & \textbf{96.15} & 95.61 \\
        $[0,\infty)$            & \textbf{97.52} & 96.11 & \textbf{95.69} \\
        \bottomrule[1.2pt]
    \end{tabular*}

\end{wraptable}

Table~\ref{tab:coeff} shows that binary selection and continuous suppression differ by at most 0.16 percentage points in normalized accuracy.
Allowing amplification improves normalized accuracy by 2.4--2.6 percentage points over continuous suppression across the three task counts.
This supports learning coefficients that both suppress and amplify components.
Allowing sign reversal yields similar accuracy to non-negative reweighting, with differences of at most 0.08 percentage points.
We therefore use $[0,\infty)$, which supports component removal, suppression, and amplification while preventing sign reversal of the fixed spectral components.

\subsection{Geometric Task Provenance}\label{app:provenance}

Polar orthogonalization preserves the column indexing of the concatenated task-wise singular vectors, but can mix their directions.
We therefore assign each component a source task by its original concatenation index and empirically assess its geometric
correspondence to that source.

\paragraph{Geometric Correspondence.}
Let $U_t$ contain the retained left singular vectors of task $t$, and let $u_j$ and $p_j^U$ denote the corresponding columns before and after polar orthogonalization.
For $n$ retained components in a layer, we define same-index cosine similarity, source-subspace energy, and nearest-source agreement as
\begin{equation}
    \begin{aligned}
        c_j^U                   &= \lvert\langle p_j^U, u_j\rangle\rvert, \\
        e_j^U                   &= \lVert U_{s(j)}^\top p_j^U \rVert_2^2, \\
        \hat{s}^U(j)            &= \arg\max_t \lVert U_t^\top p_j^U \rVert_2^2, \\
        \mathrm{Agreement}^U    &= \frac{1}{n}\sum_{j=1}^{n} \mathbf{1}\!\left[\hat{s}^U(j)=s(j)\right],
    \end{aligned}
\end{equation}
where $s(j)$ is the index-assigned source task.
The right-factor metrics are defined analogously using $V$.

Table~\ref{tab:polar_provenance} shows substantial directional alignment, with approximately 71--75\% of the left-factor energy retained in the original source-task subspace.
Although alignment weakens slightly as more tasks are merged, the nearest source matches the assigned source for every evaluated component in both factors.

\begin{table}[t]
\centering
\caption{\small
    Geometric task provenance after polar orthogonalization on ViT-B/32. Cosine similarities and source-subspace energies are averaged over retained components across all reweighted weight matrices. Nearest-source agreement is computed separately for $U$ and $V$; both yield 100\% in every setting.
}\label{tab:polar_provenance}
\small
\setlength{\tabcolsep}{10pt}
\begin{tabular*}{\linewidth}{@{\extracolsep{\fill}}lccc@{}}
    \toprule[1.2pt]
    \textbf{Metric}
    & \textbf{8 tasks}
    & \textbf{14 tasks}
    & \textbf{20 tasks} \\
    \midrule
    Mean same-index cosine ($U$)
    & 0.86 & 0.84 & 0.84 \\
    Mean same-index cosine ($V$)
    & 0.80 & 0.77 & 0.77 \\
    Mean source-subspace energy ($U$)
    & 0.75 & 0.72 & 0.71 \\
    Mean source-subspace energy ($V$)
    & 0.65 & 0.61 & 0.60 \\
    Nearest-source agreement ($U$ and $V$)
    & 100\% & 100\% & 100\% \\
    \bottomrule[1.2pt]
\end{tabular*}
\end{table}

{\revcolor
\subsection{Variability across Calibration Sets}\label{app:calib_variability}
}

\begin{wraptable}[7]{r}{0.4\linewidth}
    \vspace{-24pt}
    \centering
    {\revcolor
    \caption{
    Normalized accuracy of our method over three independently sampled calibration sets (mean $\pm$ standard deviation).
}
\label{tab:calib_variability}
\scriptsize
\setlength{\tabcolsep}{2pt}
    \begin{tabular*}{\linewidth}{@{\extracolsep{\fill}}l ccc@{}}
        \toprule[1.2pt]
                 & 8 tasks & 14 tasks & 20 tasks \\
        \midrule
        ViT-B/32 & 97.52$\pm$0.17 & 96.11$\pm$0.19 & 95.69$\pm$0.05 \\
        ViT-B/16 & 97.81$\pm$0.04 & 96.62$\pm$0.09 & 96.47$\pm$0.07 \\
        ViT-L/14 & 99.19$\pm$0.04 & 98.59$\pm$0.08 & 98.42$\pm$0.03 \\
        \bottomrule[1.2pt]
    \end{tabular*}

    }
\end{wraptable}

\leavevmode{\revcolor
All calibration-based results in Table~\ref{tab:main} and our language-model results are averaged over three independently sampled calibration sets.
\begin{table}[t]
\revcolor
\centering
\caption{\small
    MergeBench domain scores (\%) of our method over three independently sampled calibration sets (mean $\pm$ standard deviation). Avg.\ is the arithmetic mean of the five domain means.
}\label{tab:calib_variability_llm}
\small
\setlength{\tabcolsep}{4pt}
\begin{tabular*}{\linewidth}{@{\extracolsep{\fill}}lcccccc@{}}
    \toprule[1.2pt]
    \textbf{Backbone}
    & \textbf{Instruction}
    & \textbf{Math}
    & \textbf{Coding}
    & \textbf{Multilingual}
    & \textbf{Safety}
    & \textbf{Avg.} \\
    \midrule
    Llama-3.2-3B
    & 35.38 $\pm$ 0.39 & 62.01 $\pm$ 0.68 & 39.19 $\pm$ 0.29 & 41.73 $\pm$ 0.09 & 53.18 $\pm$ 0.21 & 46.30 \\
    Llama-3.2-3B-Instruct
    & 56.25 $\pm$ 0.75 & 75.41 $\pm$ 0.71 & 52.23 $\pm$ 0.44 & 41.97 $\pm$ 0.06 & 94.62 $\pm$ 0.29 & 64.10 \\
    \bottomrule[1.2pt]
\end{tabular*}
\end{table}

The standard deviation of our method is at most 0.19 points in normalized accuracy across the nine vision settings (Table~\ref{tab:calib_variability}), and Table~\ref{tab:calib_variability_llm} reports it for each language-model domain.
}

{\revcolor
\subsection{Robustness to Corrupted Test Inputs}\label{app:corruption}

We evaluate robustness to calibration–deployment shift on ViT-B/32 with 8 tasks.
The coefficients are learned on clean calibration inputs and kept fixed, and only the test inputs are corrupted with the seven corruption types used by AdaMerging~\citep{related:2024adamerging} (Figure~\ref{fig:corruption_examples}).
As shown in Table~\ref{tab:corruption}, our method achieves the highest accuracy on both clean and corrupted inputs, although every method drops substantially under corruption.

\begin{figure}[t]
\revcolor
\centering
\begin{minipage}[c]{0.38\linewidth}
    \centering
    \captionof{table}{\small
        Accuracy on clean and corrupted test inputs on ViT-B/32 with 8 tasks (average absolute accuracy, \%). Corrupted is the average over the seven corruption types.
    }\label{tab:corruption}
    \small
    \setlength{\tabcolsep}{4pt}
    \resizebox{\linewidth}{!}{%
    \begin{tabular}{lcc}
        \toprule[1.2pt]
        \textbf{Method} & \textbf{Clean} & \textbf{Corrupted} \\
        \midrule
        TSV-M (no learning) & 82.42 & 59.33 \\
        Per Layer $\times$ Task    & 85.91 & 63.51 \\
        Per Parameter chunk     & 87.05 & 64.26 \\
        Per Component (Ours)                & \textbf{88.23} & \textbf{65.58} \\
        \bottomrule[1.2pt]
    \end{tabular}%
    }
\end{minipage}
\hfill
\begin{minipage}[c]{0.60\linewidth}
    \centering
    \includegraphics[width=\linewidth]{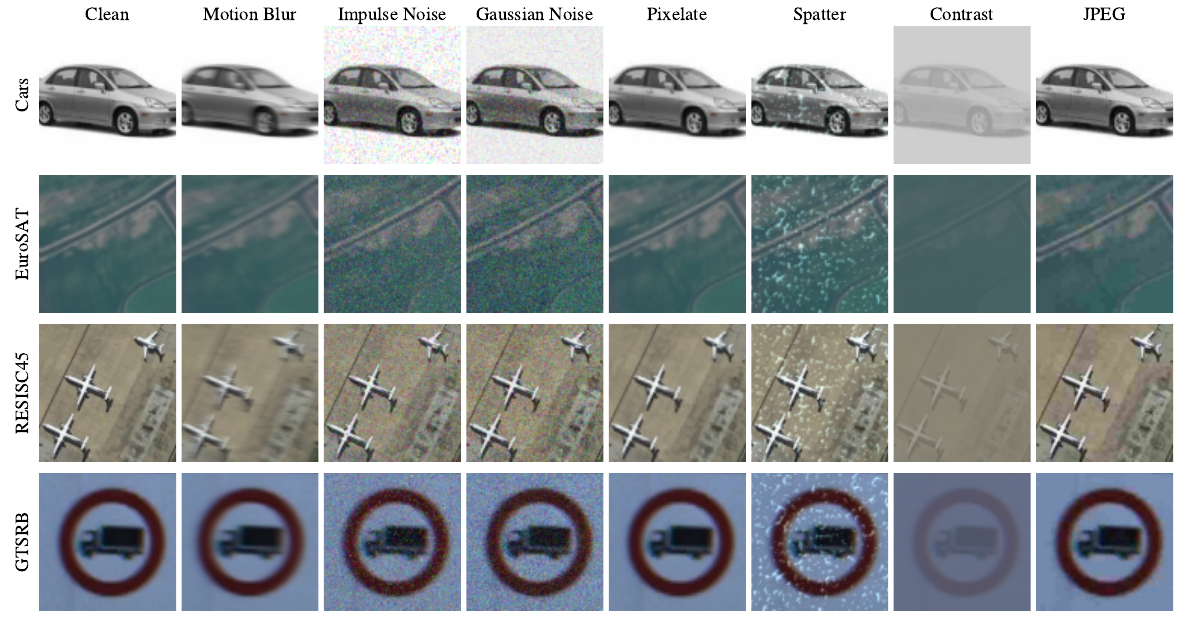}
    \captionof{figure}{\small
        Examples of the seven corruption types, shown for four of the eight tasks.
    }\label{fig:corruption_examples}
\end{minipage}
\end{figure}

}

\end{document}